%% file: main.tex
\documentclass[10pt,twocolumn,letterpaper]{article}

\usepackage{cvpr}              

\input{preamble}

\definecolor{cvprblue}{rgb}{0.21,0.49,0.74}
\usepackage[pagebackref,breaklinks,colorlinks,allcolors=cvprblue]{hyperref}

\def\confName{CVPR}
\def\confYear{2027}

\title{Spatially and Temporally Varying Biomechanical Priors for Longitudinal Registration of the Developing Brain}

\author{
Nashira Baena\textsuperscript{1}
\and
Saga N.B. Masui\textsuperscript{1}
\and
Irina Grigorescu\textsuperscript{1}
\and
Renato Besenczi\textsuperscript{2}
\and
Alena Uus\textsuperscript{1}
\and
Vanessa Kyriakopoulou\textsuperscript{1}
\and
J-Donald Tournier\textsuperscript{1}
\and
Emma Claire Robinson\textsuperscript{1}
\\[1.5ex]
\textsuperscript{1}King's College London, University of London, UK\\
\textsuperscript{2}University of Oxford, UK
}

\begin{document}
\twocolumn[{%
\renewcommand\twocolumn[1][]{#1}%
\maketitle
\begin{center}
  \centering
  \captionsetup{type=figure}
  \includegraphics[width=\linewidth]{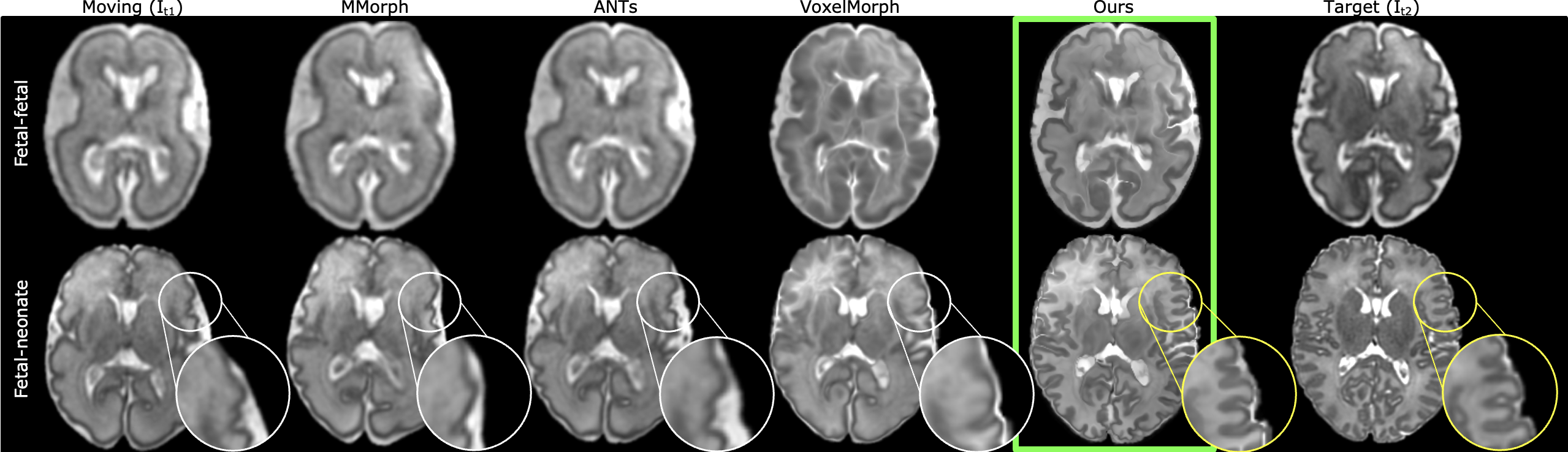}
  \captionof{figure}{\textbf{Longitudinal alignment of the developing brain:} Fetal brains change shape so dramatically over the third trimester of pregnancy that standard image registration methods (ANTs, VoxelMorph) fail to accurately align fetal MRI scans with their neonatal counterparts. We address this via a recurrent neural network that learns spatially and temporally adaptive regularisation.}
  \label{fig:predicted-T2}
\end{center}%
\vspace{1em}%
}]
\input{sec/0_abstract}    
\input{sec/1_intro}

\section*{LLM Usage Statement}
In this work, we used generative AI tools to assist with reviewing author-written text for grammar, spelling and consistency of mathematical notation. We also used generative AI tools to help format bibliographic entries and suggest titles for the paper. We have not used generative AI tools for research ideation, for the design of the method, or for the interpretation of results. Retrieval or generation of new experimental data by generative AI is not applicable to this work. We have reviewed all AI-assisted work. All AI-edited text was checked by the authors against the intended meaning and revised where necessary. We take responsibility for the final content of this work, including all text, claims, and artifacts produced with the aid of generative AI.

{
    \small
    \bibliographystyle{ieeenat_fullname}
    \bibliography{main}
}


\appendix
\section{Cross-validation fold composition}
\label{sec:cv_appendix}

Table~\ref{tab:cv_folds} details the per-fold split sizes and cohort composition.

\begin{table}[t]
\centering
\caption{Cross-validation fold composition. Each cell gives the number of longitudinal pairs, with the cohort breakdown (fetal-fetal / fetal-neonatal / neonatal-neonatal) in parentheses. Folds are subject-disjoint and stratified by cohort; the five held-out test sets tile the cohort, so all 186 pairs are evaluated exactly once.}
\label{tab:cv_folds}
\begin{tabular}{@{}lccc@{}}
\toprule
Fold & Train & Validation & Test \\
\midrule
0 & 130 (8/56/66) & 18 (1/8/9) & 38 (3/16/19) \\
1 & 130 (8/56/66) & 18 (1/8/9) & 38 (3/16/19) \\
2 & 131 (9/56/66) & 18 (1/8/9) & 37 (2/16/19) \\
3 & 131 (9/56/66) & 18 (1/8/9) & 37 (2/16/19) \\
4 & 132 (9/56/67) & 18 (1/8/9) & 36 (2/16/18) \\
\midrule
Pooled test & -- & -- & 186 (12/80/94) \\
\bottomrule
\end{tabular}
\end{table}

\end{document}

%% file: preamble.tex
\usepackage{stfloats}

%% file: sec/0_abstract.tex
\begin{abstract}
Alterations in cortical shape are a hallmark of many neurodevelopmental disorders, yet they remain difficult to detect because every brain folds differently. This means that ``normative'' development should be defined relative to each individual's starting geometry, and that longitudinal change provides more sensitive biomarkers than cross-sectional comparison to a population average. Measuring this growth, however, requires overcoming the limitations of standard image registration frameworks, which fail to handle the rapid, complex deformations of early brain expansion. Here, we propose a recurrent registration network that models development week by week, regularised by a spatiotemporally adaptive biomechanical growth prior, in which each subject's measured regional growth is distributed across weekly steps. Cortical surfaces further constrain tangential growth during training but are not required at inference. Evaluated on 186 longitudinal MRI, our approach yields biomechanically realistic transformations that reproduce cortical surface expansion with less than a third of the error of the strongest baseline (surface-area error 7.7\% vs.\ 27.7\%), while improving segmentation overlap by more than 6 Dice points (78.8 vs.\ 72.3).
\end{abstract}

%% file: sec/1_intro.tex
\section{Introduction}
\label{sec:intro}

During neurodevelopment, genetic programming, cellular processes, and mechanical forces orchestrate the folding of the cortex into its characteristic convoluted shape. Disruptions to this process alter cortical growth and folding, with downstream functional consequences implicated in disorders such as autism spectrum disorder, epilepsy, and cerebral palsy \citep{severino_definitions_2020}.

Quantifying growth and folding requires establishing correspondence between scans, typically through non-linear registration to a population template. This is an ill-posed problem because many different deformation fields can mathematically result in the same overlap of intensities. This problem worsens for longitudinal alignment of developing brains, where shape changes associated with growth can be so dramatic as to cause purely data-driven matching to break topology and produce biologically implausible warps. 

Image registration frameworks apply regularisation to make the optimisation more tractable, but this creates a trade-off in how much the tissue is allowed to deform. Traditionally, penalties are applied uniformly across the domain; however, this causes inherent tension when aligning developing brains, since different areas of the brain grow at different rates across gestation \citep{garcia2018dynamic,dasilva2025differential, xu2022spatiotemporal}, with the cortical grey matter growing much more than the white matter and subcortical tissues below. For these reasons, current classical and learning-based image-registration frameworks underestimate the deformation fields needed to align fetal brain scans to their neonatal counterparts and therefore cannot be used to quantify cortical growth (Figure~\ref{fig:predicted-T2}).

The alternative that we propose in this paper is to instead implement regularisation in a physics-informed and adaptive way that evolves across space and time. This takes inspiration from earlier work that proposed spatially-adaptive regularisation as a solution to the challenge of inter-subject human brain registration
\citep{simpson2015probabilistic}. Biomechanical models extend this further, grounding regularisation directly in the physical properties of tissue rather than in generic, data-driven smoothness priors. For example, \citet{khanal_biophysical_2016} simulated realistic longitudinal MRI in Alzheimer's disease by constraining deformation to a physically plausible tissue-loss process; and \citet{da_silva_biomechanical_2020, DaSilva2021DistinguishingNetworks} extended this towards a deep learning framework, by training a convolutional neural network to deform brain scans, optimised with a Neo-Hookean biomechanical loss.

Cortical growth modelling, however, is not a straightforward inversion of atrophy. Whereas atrophy is a gradual loss of tissue without dramatic loss of shape, folding involves rapid, large-scale expansion that generates curvature and topology absent at the outset. Regional growth rates are also not constant across development: the insula and central sulcus expand fastest in the earliest weeks of folding, while association regions, including much of the frontal cortex, grow comparatively slowly until later in gestation \citep{garcia2018dynamic,dasilva2025differential, xu2022spatiotemporal}. By this logic, regularisation must not only vary spatially across the cortex but also temporally across development.

To address these limitations, we introduce a physics-informed, learning-based framework for large-scale, non-rigid brain mapping. Our main contributions are threefold:

\begin{enumerate}
\item \textbf{Biomechanically-Guided Recurrent Modelling}: We propose a recurrent CNN that performs longitudinal registration using biomechanical constraints derived from personalised measures as well as large cross-sectional population statistics.
\item \textbf{Manifold-Aware Cortical Representation}: We explicitly model the cortex as a 2D manifold embedded in the brain volume, facilitating the learning of extreme, non-rigid cortical deformations.
\item \textbf{State-of-the-Art Performance}: Evaluated on longitudinal fetal and preterm MRI, our framework reduces median cortical surface-area error relative to the strongest baseline more than threefold (7.7\% vs. 27.7\%), while improving segmentation overlap by over 6 Dice points (78.8 vs. 72.3).

\end{enumerate}

\section{Related Works}
\label{sec:Relatedworks}

\paragraph{Medical Image registration} estimates a spatial mapping between two images by balancing an image-dissimilarity term against a smoothness penalty. Most often the largest difference between methods reduces to the parameterisation of the deformation field. Classical methods include free-form deformations (FFD) \citep{rueckert1999nonrigid} that learn hierarchical mappings through constraining deformations via displacements of control-point grids of increasing resolution; whereas, Large Deformation Diffeomorphic Metric Mapping (LDDMM) and Stationary Velocity Fields (SVF) \citep{Ashburner_2007,Avants2009Advanced} instead enforce topology by integrating velocity flows rather than directly optimising displacement fields. In all cases they optimise a solution separately for each image pair. Learning-based methods take these concepts and instead train networks to infer the velocity or displacement fields in a single forward pass. Of these, VoxelMorph \citep{balakrishnan_voxelmorph_2019} predicts a dense displacement field, its diffeomorphic variant \citep{dalca2018unsupervised, dalca2019unsupervised} instead learns an SVF; then implements scaling-and-squaring layers to exponentiate over it \citep{arsigny2006log, dalca2019unsupervised}, and SynthMorph \citep{hoffmann2022synthmorph, hoffmann2024anatomy} remains contrast invariant by training on synthesised label maps to remain contrast-agnostic.

\paragraph{Surface-based registration} Relative to the alignment of more rounded subcortical structures, the matching of the cortical surface is a much harder target, since there is not enough information provided from intensity alone to know how to deform a smooth lissencephalic, fetal surface onto a highly-folded, neonatal cortex. So, a plausible-looking warp can place a fold at the wrong location, breaking topology and discarding any meaningful correspondence with the functional parcellation of the sheet. Surface mapping addresses this problem directly: instead fitting closed genus-0 surfaces to each cortical hemispheres, projecting these to spheres \citep{fischl1999cortical}; then aligning these with geometric descriptors such as sulcal depth and curvature. Common methods include Spherical Demons \citep{yeo2010spherical} and Multimodal Surface Matching (MSM) \citep{robinson_msm_2014, besenczi2024high}. One remaining problem is that the alignment between cortical anatomical surfaces is implicit (obtained by projecting one surface onto the other using correspondences learnt on the sphere). To encourage biological plausibility, methods such as anatomical MSM \citep{robinson_multimodal_2018} regularise spherical displacements by penalising the strain they induce in the resulting anatomical deformation.

\paragraph{Joint volume and surface registration} While spherical mapping can address the correspondence problem at the cortex, it is problematic for analyses that consider subcortical structures and white matter tracts. For these reasons, some methods such as \citep{ahmad2019, csvr} seek to diffuse surface mappings back into the volume space using learnt transforms. However, they still run separate sequential steps rather than solving both problems jointly, and rely on precomputed surfaces at test time. Since surface processing can be an involved and error prone step \citep{grigorescu_fetalseg_cotan}, we address these challenges through using surface guidance purely as regularisation during training; not requiring them for inference. 

\section{Methods}

\begin{figure}[ht]
\begin{center}
\includegraphics[width=\linewidth]{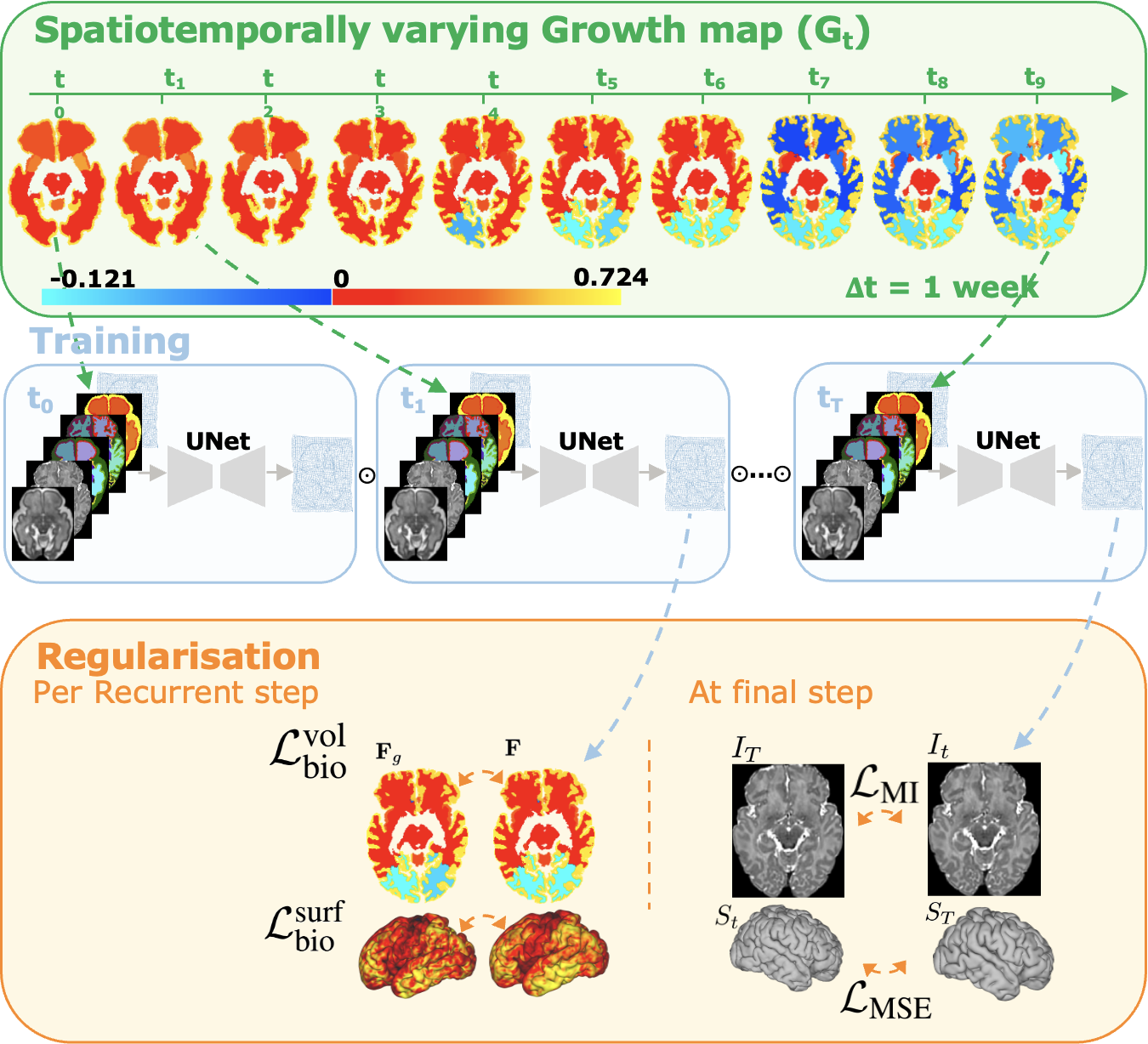}
\end{center}
\caption{Our framework is based on a recurrent registration in which weekly shape changes are parameterised by a multi scale stationary velocity field (SVF). At each iteration $t$, a U-Net takes as input the longitudinal MRI pair ($I_0, I_T$) and their segmentation labels ($L_0, L_T$), together with the accumulated displacement field ($\phi_{t-1}$) and a spatiotemporally varying volumetric growth map, $G_t$ (Green) as conditioning. During training, we regularise the cumulative deformation field at each incremental step through a biomechanical model of growth, on the volume using $G_t$, and tangentially on the surface by propagating the deformation field to the surface mesh and computing areal change (Orange). Similarity terms on both volume (mutual information \& Dice) and surface (mean squared error) are supervised only at the final step.}
\label{fig:architecture}
\end{figure}

We frame longitudinal growth as a recurrent registration problem and build a model that learns a deformation field $\phi$, which transforms an input MRI volume $I_{0}$ and its tissue parcellation $L_{0}$ towards a reference $I_{T}, L_{T}$ of \textit{the same individual} scanned at a later developmental stage. Notably, we condition the registration on a spatiotemporal growth map which varies at each step of the recurrence (see Figure~\ref{fig:architecture}). At inference, the model requires only the two images and their segmentations, from which the growth map is computed. Surfaces (moving $S_{0}$ and target $S_{T}$) are used during training only, to constrain the mechanical regularisation relative to the differential tangential expansion of the cortical plate.

\subsection{Background on the mechanics of brain deformation modelling}
\label{sec:background}
During neurodevelopment, cortical layers expand tangentially at substantially higher rates than underlying subcortical tissue, driving mechanical instability, buckling, and folding \citep{tallinen_gyrification_2014}. This process has been computationally modelled using finite element methods that treat brain tissues as hyperelastic materials \citep{tallinen_growth_2016,tallinen_gyrification_2014,budday_role_2014} undergoing growth and minimising residual strain energy.

Following the standard morphoelastic decomposition \citep{rodriguez1994stress}, the  deformation gradient $\mathbf{F}$ is multiplicatively decomposed into a stress-free growth tensor $\mathbf{F}_g$ and an elastic distortion tensor $\mathbf{F}_e$:
\begin{equation}
\mathbf{F} = \mathbf{F}_e \mathbf{F}_g \implies \mathbf{F}_e = \mathbf{F} \mathbf{F}_g^{-1}.
\label{eq:F_e}
\end{equation}
Writing $J = \det(\mathbf{F}_e)$, the Neo-Hookean strain energy density in $d$ dimensions is given by:
\begin{equation}
W_d(\mathbf{F}_e) = \frac{\mu}{2}\Big( \mathrm{tr}(\mathbf{F}_e^{\top}\mathbf{F}_e)\, J^{-2/d} - d \Big) + \frac{\kappa}{2}\,(J-1)^2,
\label{eq:biomech}
\end{equation}
where $\mu$ is the shear modulus penalising shape distortions (set to $\mu=1$), and $\kappa$ is the bulk modulus penalising residual volume changes (set to $\kappa=100\mu$), thereby driving $\det(\mathbf{F}) \rightarrow \det(\mathbf{F}_g)$.

\textbf{Computing growth $(\mathbf{F}_g)$} In \citet{khanal_biophysical_2016} and \citet{da_silva_biomechanical_2020, DaSilva2021DistinguishingNetworks}, $\mathbf{F}_g$ is inferred directly from longitudinal MRI scans of Alzheimer's patients by measuring regional volume changes derived from an atlas. This results in a spatially varying ``atrophy'' map, where a different $\mathbf{F}_g$ is prescribed isotropically per tissue segmentation region (highlighted in the green panel of Figure~\ref{fig:architecture}).

In cortical folding, however, this is less straightforward. Whereas atrophy involves a gradual loss of tissue, folding involves rapid, anisotropic, large-scale local expansion that generates curvature and topology absent at the outset. Growth prescribed and evaluated equally in all directions therefore cannot fully resolve the differential tangential expansion driving the folds. This motivates measuring folding growth relative to the cortical geometry, as done previously for population studies \citep{dasilva2025differential,garcia2018dynamic} and all physics-informed simulations \citep{budday_mechanical_2014-1,tallinen_gyrification_2014,tallinen_growth_2016}.

\begin{figure}[ht]
\begin{center}
\includegraphics[width=\linewidth]{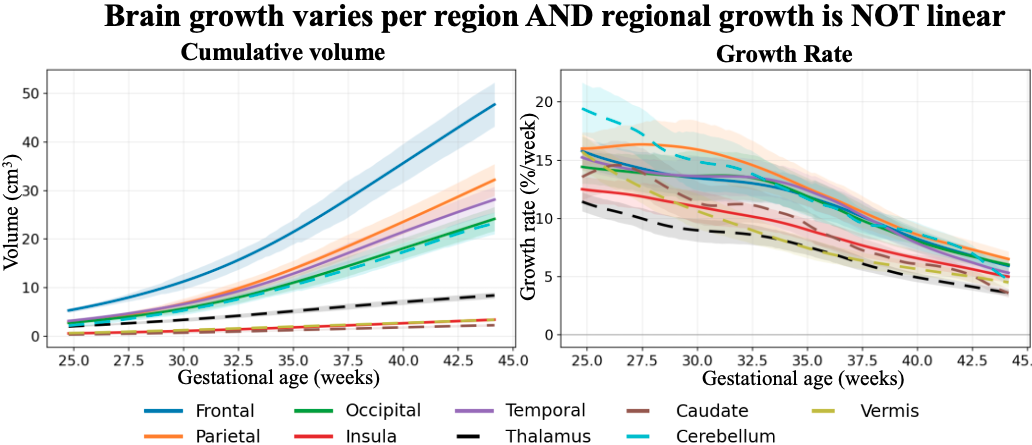}
\end{center}
\caption{Regional brain growth is non-linear and region-specific. Smoothing-spline fits of regional volume against gestational age showing $\pm1$ SD of the per-scan measurements about the fit. (Left) cumulative volume (cm$^3$); (Right) proportional growth rate (\%\,per week), which starts high at early gestations then declines towards term at a region-dependent pace.}
\label{fig:nonlineargrowth}
\end{figure}

Growth varies not only in magnitude across regions but also in its temporal profile. Within each region growth is non-linear, following an approximately exponential trajectory whose rate is region-specific \citep{xu2022spatiotemporal} (see also Figure~\ref{fig:nonlineargrowth}). Consequently, $\mathbf{F}_g$ should be prescribed not only per region but also per gestational week.

\subsection{Proposed spatiotemporal growth prior}
\label{sec:prior_construction}
We propose to condition longitudinal registration on spatiotemporally varying volumetric growth priors, with the growth regularised biomechanically on both volume and surface via penalising strain-energy (\cref{sec:optim}). The volumetric prior, $\{G_t\}_{t=0}^T$ (see Figure~\ref{fig:architecture} (Green)), is defined as spatially and temporally varying -- with growth prescribed per segmented tissue per unit time. In practice this is represented by generating a separate growth map for each pass through the recurrent network and thus each week of gestation.

\textbf{Construction of spatiotemporal prior $\mathbf{G_t}$} Total growth of each region $r$ is derived from an exponential model of growth. We derive magnitude of change directly from the individual's own scans, $R_r = V_r(T)/V_r(0)$, but, in the absence of intermediate acquisitions for each subject, exponential growth rates ($c_t(r)$) are instead derived from a cross sectional population: 
\begin{equation} c_t(r) = \frac{\log V^{\mathrm{pop}}_r(t) - \log V^{\mathrm{pop}}_r(0)}{\log V^{\mathrm{pop}}_r(T) - \log V^{\mathrm{pop}}_r(0)}, \qquad G_t(r) = R_r^{\,c_t(r)}. \label{eq:schedule} 
\end{equation} 
For this, an exponential growth curve $V^{\mathrm{pop}}_r(t)$ is derived for each label: regressing regional volumes against gestational age using a smoothing spline~\citep{virtanen2020scipy} (Figure~\ref{fig:nonlineargrowth}). This allows us to derive personalised growth trajectories by distributing each subject's growth over weekly steps in log-volume space.

Note that, since $c_0(r)=0$ and $c_T(r)=1$, we have $G_0(r)=1$ and $G_T(r)=R_r$, such that the endpoint is constrained to exactly match measured individual growth, while intermediate shapes follow the population trend.

\subsection{Full Framework Overview}

Figure~\ref{fig:architecture} summarises our framework. The recurrent network (Section~\ref{sec:architecture}) is applied $T$ times with shared weights, where $T$ is the number of weeks between the two scans rounded to the nearest week.  Operating in a coarse-to-fine manner, each level of the decoder outputs a multi-scale SVF \citep{Ashburner_2007}.

Let $\phi_{t-1}$ denote the cumulative forward transformation from the source anatomy at $0$ to its configuration after $t-1$ developmental steps, with $\phi_{0}=\operatorname{Id}$. At iteration $t$, the network receives the deformed moving image ($I_{t} = I_{0}\circ\phi_{t-1}$) and target image ($I_{T}$), the current warped source segmentation ($L_{t} = L_{0} \circ \phi_{t-1}$), the target segmentation ($L_{T}$), the voxel-wise growth-conditioning map, $G_{t}$ (see section~\ref{sec:prior_construction}), and the cumulative field from the previous step $\phi_{t-1}$:
\begin{equation}
\{v_l\}_{l=1}^{4} = h_\zeta\!\left(I_{t},\,I_{T},\,L_{t},\,L_{T},\,G_{t},\,\phi_{t-1}\right).
\label{eq:input}
\end{equation}

These fields are upsampled to full resolution, summed, and smoothed with a Laplacian filter constrained within each tissue region, giving the velocity field $v_t$. The incremental transformation $\psi_t$ is then obtained by integrating $\tfrac{d\phi_\tau(x)}{d\tau}=v_t(\phi_\tau(x))$ over $\tau\in[0,1]$ using a forward Euler scheme with $k_{\text{steps}}$ uniform steps ($\Delta \tau=1/k_{\text{steps}}$). The cumulative deformation field is then updated via composition, $\phi_t = \psi_t\circ\phi_{t-1}$, carrying the source anatomy from $0$ to $t$ weeks. An inverse field $\phi^{-1}_t$ is propagated alongside by composing the backward increments and is used to resample the image and label volumes, while the forward field advects the surface vertices, $S_{t}=S_{0} \circ\phi_t$.

For each week, the framework produces a warped image and segmentation, a cumulative transformation, and the deformed white and pial surfaces.

\subsection{Network architecture}
\label{sec:architecture}
The network $h_\zeta$ (Eq.~\ref{eq:input}) is a 3D U-Net \citep{ronneberger2015unet} with five encoder levels of 8, 16, 32, 64 and 128 channels ($2.96$M parameters) that operates on the full-resolution volume. Each level consists of two gated convolution blocks \citep{yu2019freeform} with $3\times3\times3$ kernels. Down-sampling is performed by strided gated convolutions, giving feature maps at $1$, $\tfrac12$, $\tfrac14$ and $\tfrac18$ of the input resolution (the deepest level stays at $\tfrac18$), and the decoder mirrors the encoder with trilinear up-sampling and skip connections by concatenation. The network takes eight input channels: the warped moving image $I_t$, the target image $I_T$, the warped moving and target label maps $L_t$ and $L_T$, the growth map $G_t$, and the three components of the cumulative field $\phi_{t-1}$.

\subsection{Optimisation}
\label{sec:optim}

\paragraph{Biomechanical regularisation} At each recurrent step $t$, the gradient of the cumulative deformation $\mathbf{F}_t=\nabla\phi_t$ is regularised towards the deformation prescribed up to that week, $\mathbf{F}_{g,t}$, by penalising the strain energy $W_d$ of the elastic distortion $\mathbf{F}_{e,t}=\mathbf{F}_t\mathbf{F}_{g,t}^{-1}$ (Eq.~\ref{eq:F_e}). The loss is the root-mean-square of the strain energy (Eq.~\ref{eq:biomech}) over the $T$ recurrent steps and the $N$ elements of the domain:
\begin{equation}
\mathcal{L}_{\text{bio}} = \sqrt{\tfrac{1}{TN}\textstyle\sum_{t=1}^{T}\sum_{i=1}^{N} W_d(\mathbf{F}_{e,t,i})^2},
\label{eq:bioloss}
\end{equation}
where $d$ is the dimension of the domain. On the volume ($\mathcal{L}_{\text{bio}}^{\text{vol}}$), $d=3$, growth is three-dimensional and the elements are the voxels. The cumulative prescribed growth is derived from the spatiotemporal prior as $\mathbf{F}_{g,t}=\left(G_t(r)/G_{t_0}(r)\right)^{1/3}\mathbf{I}$ in region $r$. To further encourage exponential growth of the cortical plate, we additionally supervise surface deformations using correspondences estimated by aMSM \citep{robinson_multimodal_2018}. Specifically, for each triangle we compute $\mathbf{F}_t$, the $2\times2$ deformation gradient in its local tangent plane, and set the target surface growth $\mathbf{F}^S_g$ to match the areal expansion calculated between corresponding faces of the moving and target meshes after aMSM alignment.

\begin{table*}[t]
  \caption{Results on all 186 pairs. Cells give the mean over the 186 pairs. For the cross-validated models (VoxelMorph and ours) the number after $\pm$ is the standard deviation across the five folds. Bold: highest Dice, lowest $\%|J|\leq0$, and the mean closest to the ground truth for GI, volume and surface area.}
  \label{tab:results}
  \centering
  \begin{tabular*}{\linewidth}{@{\extracolsep{\fill}}lcccccc@{}}
    \toprule
    Method & Dice $\uparrow$ & \%$|J|\leq0$ $\downarrow$ & GI & Tot.\ vol. (cm$^3$) & SA white (cm$^2$) & SA pial (cm$^2$) \\
    \midrule
    No registration & 58.3 & \textbf{0.00} & 1.43 & 291 & 475 & 514 \\
    MMORF & 61.1 & \textbf{0.00} & 1.43 & 288 & 475 & 515 \\
    ANTs & 65.8 & \textbf{0.00} & 1.45 & 292 & 492 & 530 \\
    SynthMorph & 67.2 & \textbf{0.00} & 1.42 & 307 & 478 & 518 \\
    VoxelMorph & 72.3 $\pm$ 0.4 & \textbf{0.00 $\pm$ 0.00} & 1.60 $\pm$ 0.03 & \textbf{326 $\pm$ 11} & 569 $\pm$ 23 & 609 $\pm$ 26 \\
    Ours (no recurrence) & 67.0 & 34.4 & -- & 367 & -- & -- \\
    Ours (no bio) & 82.8 & 10.23 & 1.94 & 320 & 770 & 715 \\
    Ours & \textbf{78.8 $\pm$ 1.4} & 0.06 $\pm$ 0.03 & \textbf{1.89 $\pm$ 0.04} & 316 $\pm$ 12 & \textbf{728 $\pm$ 27} & \textbf{727 $\pm$ 29} \\
    Ground truth & -- & -- & 2.18 & 323 & 813 & 843 \\
    \bottomrule
  \end{tabular*}
\end{table*}

\begin{table*}[t]
  \small
  \caption{Median error against the target (ground truth) over all 186 pairs. Error: median absolute difference between prediction and target. Rel.\ error: the same difference as a percentage of the target (lower is better). The number after $\pm$ is the standard deviation over the five folds of the per-fold medians. For methods without training the folds are subsets of the same pairs. The last row gives the mean target value.}
  \label{tab:errors_median}
  \centering
  \begin{tabular*}{\linewidth}{@{\extracolsep{\fill}}lcccccccc@{}}
    \toprule
    Method & \multicolumn{2}{c}{GI} & \multicolumn{2}{c}{Tot.\ vol.\ (cm$^3$)} & \multicolumn{2}{c}{SA white (cm$^2$)} & \multicolumn{2}{c}{SA pial (cm$^2$)} \\
    \cmidrule(lr){2-3}\cmidrule(lr){4-5}\cmidrule(lr){6-7}\cmidrule(lr){8-9}
    & Error & Rel.\ error (\%) & Error & Rel.\ error (\%) & Error & Rel.\ error (\%) & Error & Rel.\ error (\%) \\
    \midrule
    No registration & 0.74 $\pm$ 0.03 & 35.1 & 19.5 $\pm$ 2.1 & 6.6 & 301 $\pm$ 14 & 39.8 & 293 $\pm$ 13 & 37.4 \\
    MMORF & 0.73 $\pm$ 0.03 & 34.4 & 19.9 $\pm$ 1.8 & 6.4 & 297 $\pm$ 13 & 38.9 & 290 $\pm$ 14 & 36.6 \\
    ANTs & 0.72 $\pm$ 0.04 & 33.9 & 22.8 $\pm$ 1.7 & 6.9 & 278 $\pm$ 19 & 38.1 & 278 $\pm$ 16 & 35.8 \\
    SynthMorph & 0.74 $\pm$ 0.03 & 35.1 & 12.8 $\pm$ 1.2 & 4.3 & 300 $\pm$ 13 & 39.5 & 293 $\pm$ 14 & 37.4 \\
    VoxelMorph & 0.53 $\pm$ 0.06 & 25.4 & 12.3 $\pm$ 0.6 & 4.0 & 203 $\pm$ 20 & 27.7 & 198 $\pm$ 15 & 26.0 \\
    Ours & \textbf{0.17 $\pm$ 0.07} & \textbf{8.1} & \textbf{9.6 $\pm$ 1.8} & \textbf{3.1} & \textbf{65 $\pm$ 12} & \textbf{7.7} & \textbf{63 $\pm$ 27} & \textbf{8.3} \\
    \midrule
    Target (mean) & \multicolumn{2}{c}{2.18} & \multicolumn{2}{c}{323} & \multicolumn{2}{c}{813} & \multicolumn{2}{c}{843} \\
    \bottomrule
  \end{tabular*}
\end{table*}

\paragraph{Similarity}
Similarity measures are computed at the final step only. Image similarity is computed as global mutual information, $\mathcal{L}_{\text{MI}}$. Anatomical alignment is enforced via a soft Dice loss, $\mathcal{L}_{\text{Dice}}$, over tissue segmentations. Surface deformations are supervised with a mean squared error loss, $\mathcal{L}_{\text{MSE}}$, imposed between the vertices of the deformed white and pial surfaces and their target coordinates, with vertex correspondences precomputed using aMSM \citep{robinson_multimodal_2018}. 

\paragraph{Regularisation and total objective} Finally, map invertibility and mesh quality are preserved by four regularisers: (i) a loss $\mathcal{L}_{J}$ that penalises non-positive Jacobian determinants, $\det(\nabla\phi) \le 0$, which indicate regions where the deformation $\phi$ is locally non-invertible (i.e.\ non-diffeomorphic) and therefore also biologically implausible; (ii) a diffusion regulariser $\mathcal{L}_{\text{diff}}$ penalising extreme deformation gradients \citep{dalca2019unsupervised}; (iii) a cotangent Laplacian mesh-smoothing term $\mathcal{L}_{\text{lap}}$; and (iv) a mesh normal-consistency loss $\mathcal{L}_{\text{nc}}$. The total objective is
\begin{equation}
\begin{split}
\mathcal{L} = {} & w_{\text{MI}}\mathcal{L}_{\text{MI}} + w_{\text{Dice}}\mathcal{L}_{\text{Dice}} + w_{\text{MSE}}\mathcal{L}_{\text{MSE}} \\
& + w^{\text{vol}}_{\text{bio}}\mathcal{L}^{\text{vol}}_{\text{bio}} + w^{\text{surf}}_{\text{bio}}\mathcal{L}^{\text{surf}}_{\text{bio}} \\
& + w_{J}\mathcal{L}_{J} + w_{\text{diff}}\mathcal{L}_{\text{diff}} + w_{\text{lap}}\mathcal{L}_{\text{lap}} + w_{\text{nc}}\mathcal{L}_{\text{nc}},
\end{split}
\label{eq:loss}
\end{equation}
where the weights $w$ balance the contribution of each term (values in \cref{sec:impl}).

\begin{figure*}[h]
\centering
\includegraphics[width=\linewidth]{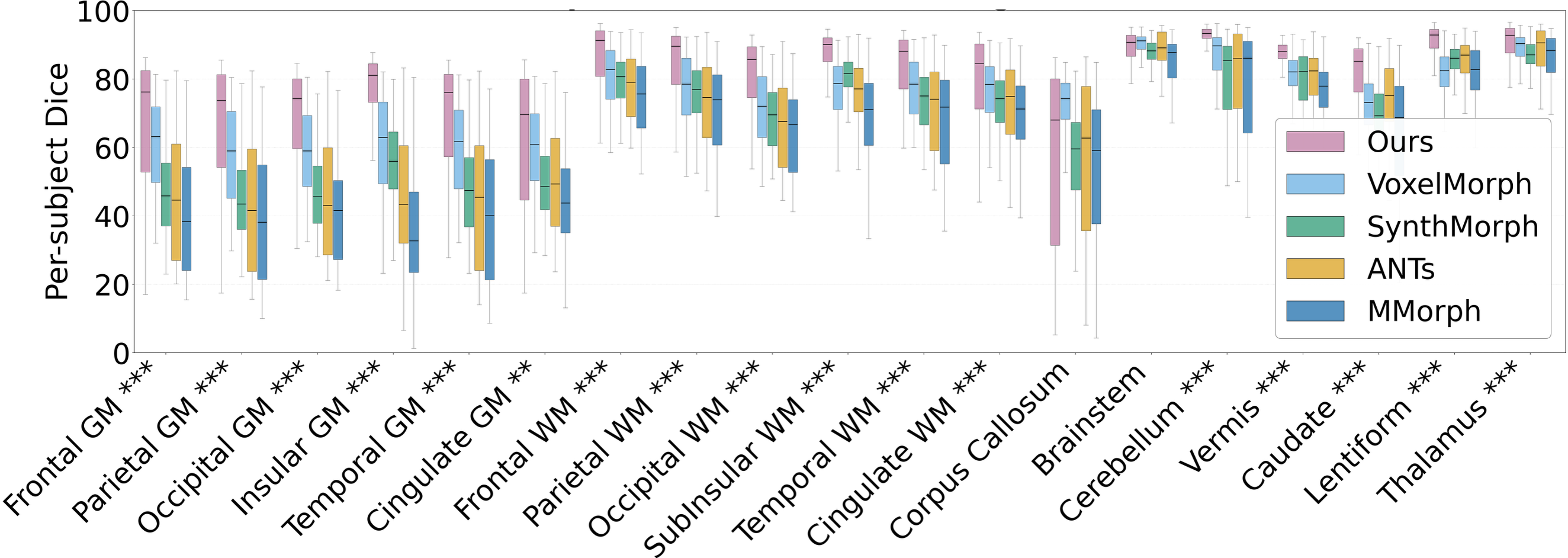}
\caption{Dice per structure over all 186 pairs (left and right labels combined). Boxes show the median and interquartile range, whiskers extend to 1.5 times the interquartile range. Our model and VoxelMorph were evaluated by 5-fold cross-validation. GM: cortical grey matter, WM: white matter. Asterisks give the significance of our Dice against the strongest baseline in that structure (paired Wilcoxon signed-rank test over the 186 pairs, Holm-corrected over the 19 structures): *** $p<0.001$, ** $p<0.01$.}
\label{fig:Dice_breakdown}
\end{figure*}

\section{Experiments}
\subsection{Experimental setup}
\paragraph{Data, Acquisition \& Preprocessing}
\label{sec:data}
T2-weighted fetal and neonatal brain MRI were drawn from the Developing Human Connectome Project (dHCP; REC 14/LO/1169), acquired on a 3T Philips
Achieva system using dedicated fetal and neonatal protocols, and reconstructed to 0.5 mm isotropic resolution in standard radiological space \citep{price2019dhcp, corderogrande2019fetal, edwards2022dhcp}. Segmentations for both cohorts were obtained with multi-BOUNTI \citep{uus2026multibounti}, resulting in 43 regional labels. White (inner) and pial (outer) cortical surfaces were extracted with learning-based pipelines \citep{grigorescu_fetalseg_cotan, ma2023dhcp} on regularly tessellated icospheres (40{,}962 vertices per hemisphere), together with sulcal depth and curvature metrics. Vertex-wise target correspondences between the two scans of each pair were computed by registering the two cortical surfaces with aMSM~\citep{robinson_multimodal_2018}, driven with sulcal depth feature maps. T2w volumes were aligned to a dHCP T2w template with a 12-dof affine registration using FSL FLIRT~\citep{jenkinson2001global} applied to the segmentations and to the surfaces, so that the learnt deformation captures shape change rather than global size.

The cohort comprised $1{,}143$ cross-sectional scans from a total of $987$ subjects, which were used to fit the population growth atlas. The model itself was trained only on the longitudinal subset: subjects with two sessions, yielding $186$ pairs spanning fetal-to-fetal, fetal-to-neonatal and neonatal-to-neonatal intervals across gestational ages $21.43$-$44.86$ weeks. Note, neonatal-to-neonatal references preterm babies scanned shortly after birth and at term-equivalent age.

All learning-based models were trained and evaluated under 5-fold cross-validation, with all 186 longitudinal pairs split across five folds stratified by developmental phase (fetal-to-fetal, fetal-to-neonatal, neonatal-to-neonatal), as well as scan-interval tercile. Data splits within each fold were split 70/10/20 train/validation/test split, every pair was held out for testing in exactly one fold (see Appendix~\ref{sec:cv_appendix}, Table~\ref{tab:cv_folds}). All reported metrics were pooled across the five held-out test sets and summarised as the mean.

\paragraph{Implementation details}
\label{sec:impl}
The framework was implemented in PyTorch \citep{paszke2019pytorch}, with mesh operations in PyTorch3D \citep{ravi2020pytorch3d} and the mutual information loss from MONAI \citep{cardoso2022monai}. Models were optimised with AdamW \citep{loshchilovdecoupled2019} at a learning rate of $1\times10^{-4}$, with gradient clipping (max-norm 1.0) at a batch size of one. We set $w_{\text{MI}}=25$, $w_{\text{Dice}}=10$, $w_{\text{MSE}}=100$, $w^{\text{vol}}_{\text{bio}}=10^{-2}$, $w^{\text{surf}}_{\text{bio}}=10^{-5}$, $w_{J}=10$, $w_{\text{diff}}=0.1$, $w_{\text{lap}}=10^{-2}$ and $w_{\text{nc}}=1.5\times10^{-3}$ chosen on the validation set to balance the magnitudes of the loss terms. Velocity fields were integrated with $k_{\text{steps}}=14$ Euler steps. Velocity and displacement fields were interpolated trilinearly, MRI intensities with cubic B-splines, and label maps with nearest-neighbour interpolation. The implementation is available at \url{[ANONYMISED REPOSITORY]}. 

\begin{figure*}
  \centering
  \includegraphics[width=\linewidth]{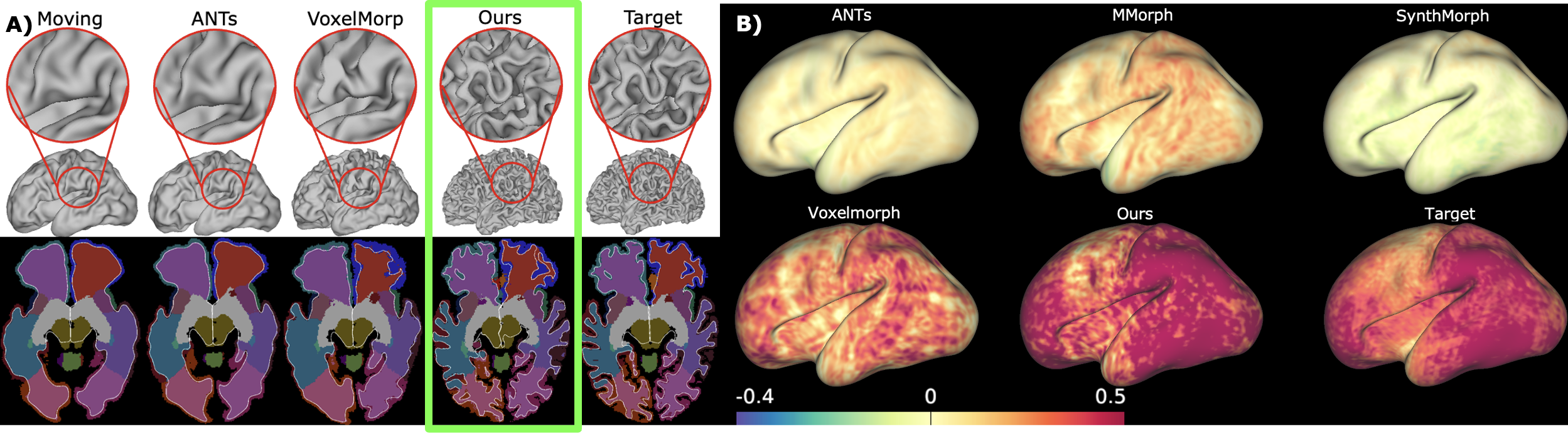}
  \caption{Folding of the cortical surface. A) 3D surface morphology (top) and the warped segmentation with its surface contour (bottom), for a classical (ANTs) and a learning-based (VoxelMorph) baseline and for our method, alongside the moving and target. B) Areal distortion maps projected onto an inflated surface (colour is log$_2$ areal ratio), computed between the moving and deformed surfaces; the target distortion is derived from surface-based registration (aMSM).}
  \label{fig:SA}
\end{figure*}

\paragraph{Baselines} We compared against four registration frameworks: Diffeomorphic VoxelMorph \citep{dalca2019unsupervised}, the most widely used and cited learning-based method, was trained from scratch. SynthMorph \citep{hoffmann2022synthmorph, hoffmann2024anatomy} was used off the shelf, as it is contrast-agnostic by design. ANTs \citep{Avants2009Advanced} is a state-of-the-art classical diffeomorphic method that optimises SVFs, and MMORF \citep{lange2024mmorf} is a recent classical FFD framework that learns multimodal mappings under biomechanically-motivated regularisation. Since none of these volumetric baselines directly map surfaces, all surface metrics were obtained by advecting the moving surface mesh, $S_0$, through their predicted deformation fields. We were unable to benchmark against surface-and-volume methods \citep{ahmad2019, csvr} due to the incomplete nature of their open-source code implementations.

\paragraph{Ablations} To isolate the contribution of the growth prior, \emph{Ours (no bio)} keeps the architecture and training schedule but removes $G_t$ from the network input and sets $w^{\text{vol}}_{\text{bio}}=w^{\text{surf}}_{\text{bio}}=0$. To isolate the contribution of the recurrence, \emph{Ours (no recurrence)} keeps the architecture, growth prior and training schedule but replaces the week-by-week recurrent trajectory with a single forward pass that predicts the full $t_1\!\rightarrow\!t_2$ deformation in one step conditioned on the total cumulative growth $G_{\Delta t}$. 

\paragraph{Evaluation}
Image registration is ill-posed, trading off encouraging the overlap of moving and reference images against the biological plausibility of the resulting warps. We therefore evaluate across three aspects: 

\begin{enumerate}
\item \textbf{Alignment accuracy:} measured from Dice overlap between the warped and target segmentations, reported per region (Figure~\ref{fig:Dice_breakdown}) and across the whole brain (Table~\ref{tab:results}); 
\item \textbf{Deformation regularity:} calculated from the percentage of non-positive Jacobian determinants; 
\item \textbf{Growth fidelity:} asks whether the deformed brain remains anatomically coherent, assessed from: the gyrification index (GI) -- how folded the cortex is, as the ratio of pial surface area to its convex-hull area; the total-brain volume error -- which, unlike Dice, captures size discrepancies independently of spatial overlap; and cortical surface-area reported as error relative to ground truth (reference) white and pial surfaces. Finally, we qualitatively assess whether each brain reaches its expected shape by comparing the deformed and target T2 volumes (Figure~\ref{fig:predicted-T2}) and the predicted and ground-truth cortical surfaces, their segmentations, and areal-distortion maps showing how much each region of the surface has grown between the two time points (Figure~\ref{fig:SA}). We specifically consider a common failure mode of registration frameworks: pairs whose first time point is very young, often fetal, with a cortex that is still smooth and unfolded, paired against a much later scan (after term-equivalent age). Both force the registration to synthesise more of the folding process, so we order per-subject performance relative to the first time-point (from youngest to oldest) and from the largest to the smallest inter-scan gap (Figure~\ref{fig:young_and_gap}).
\end{enumerate}
Growth fidelity is reported in native anatomical space by adding back the global growth estimated from affine pre-alignment to the template space. Performance without registration, i.e.\ following affine alignment alone, is reported as a reference for how far apart the two time points begin (Table~\ref{tab:results}).
Table~\ref{tab:results} reports means over the 186 pairs, with the standard deviation across the five folds for the cross-validated models, and Table~\ref{tab:errors_median} the median absolute and relative error. Differences between methods were tested with paired two-sided Wilcoxon signed-rank tests over the 186 pairs, Holm-corrected for multiple comparisons.

\subsection{Results}

Table~\ref{tab:results} reports all metrics over the 186 subject pairs. Our model reaches a Dice of 78.8 against 72.3 for the strongest baseline (VoxelMorph), but folding metrics separate these methods even more clearly with baselines meeting target volumes but underfolding the cortex (gyrification index 1.42-1.60), resulting in surfaces that undershoot the reference cortical surface area by 27.7-39.5\% (white) and 26.0-37.4\% (pial) (Table~\ref{tab:errors_median}); whereas, our model reaches a gyrification index of 1.89 (target 2.18) with a surface-area error of 7.7\%/8.3\% (white/pial) while matching total-brain volume to 3.1\%. Removing our biomechanical conditioning and regularisation raises Dice to 82.8 but collapses regularity, with non-positive Jacobians rising to 10.23\%, confirming that the growth prescription is what keeps the deformed anatomy plausible. Removing the recurrence degrades performance more severely, reducing Dice to 67.0 and rendering $34.4\%$ of Jacobians non-positive, which leaves the predicted surfaces non-manifold ($\approx$37\% of faces self-intersect) so their area and gyrification index are geometrically undefined (``--'' in Table~\ref{tab:results}).

\begin{figure}[t]
\centering
\includegraphics[width=\linewidth]{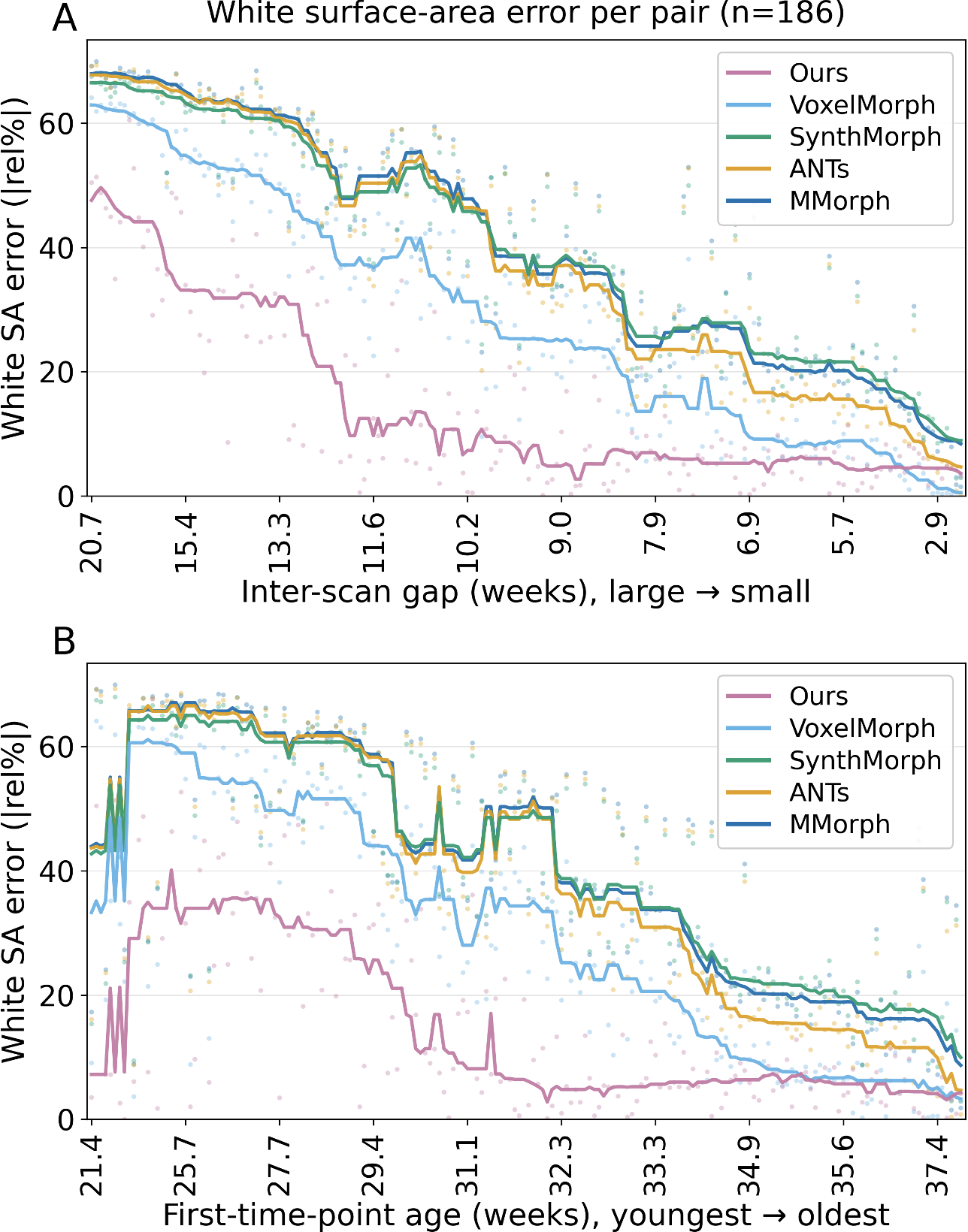}
\caption{Per-subject white-matter surface-area error per method, with subjects ordered by inter-scan gap (top; large $\rightarrow$ small) and by first-time-point age (bottom; youngest $\rightarrow$ oldest).}
\label{fig:young_and_gap}
\end{figure}

Qualitative comparisons in Figure~\ref{fig:predicted-T2} further underline this difference, emphasising that the proposed method benefits most the younger fetal-to-fetal and fetal-to-neonatal mappings. These benefits generalise across the entire brain. Our model has a significantly higher Dice than the strongest baseline in 17 of the 19 structures (p-values), including every cortical and lobar white-matter structure, with the largest margin in the cortex where folding-driven shape change is greatest (+8.9 on average over VoxelMorph, up to +15.7 in the insula) and +7.0 on average in lobar white matter (Figure~\ref{fig:Dice_breakdown}). Figure~\ref{fig:SA} examines the surface directly: ANTs and VoxelMorph produce only shallow, broad gyral undulations and miss the fine, deep sulci of the target, whereas our method recovers the interdigitated ribbon and deep folds of the term brain, so a high Dice can be reached without synthesising anatomically plausible new folds. This holds most strongly in the hardest cases (Figure~\ref{fig:young_and_gap}): the error of every method increases for the youngest first time-points and the largest inter-scan gaps, but ours remains lowest where the required expansion is greatest (median white surface-area error 31.7\% in the youngest third of pairs, against 52.7\% for VoxelMorph and 61.4\% for the best of the remaining baselines).

\section{Conclusion}

We propose a recurrent image registration framework for learning spatial mappings that can encode the extreme deformation of cortical folding across neurodevelopment. It works through conditioning the deformation on a biomechanical growth prior that varies across space and time, supervised on both the volume and the surface manifold. Existing methods underfold the cortical sheet yet score well on Dice, the standard registration metric, revealing that overlap alone does not capture folding. Our method instead reproduces the morphological complexity of the target geometry, improving the anatomical surface metrics, which reflect the biological fidelity of the deformation, as well as Dice overlap. Ablations show that our proposed spatiotemporally variable regularisation improves the biological plausibility of the resulting warps. Moreover, growth maps estimated from these transforms replicate those from state-of-the-art aMSM analyses. Through this approach we can in future compare the normative growth of fetal cohorts against preterm and clinical populations to better map the brain areas most impacted by these conditions, to ultimately understand the mechanisms by which these result in cognitive impairment.

Our study is nonetheless limited by the size of the longitudinal cohort, in particular the scarcity of the youngest fetal scans paired to term, which restricts coverage of the largest deformations; this is somewhat unavoidable due to the challenges and costs associated with acquiring these scans; moreover, it relies on precomputed surface-derived growth priors, though only for training, and volumetric segmentations. Future work will seek to leverage synthetic data to train and validate on a larger cohort, while improving robustness with data augmentation. Longer term, the objective is to extend beyond spatial mapping towards leveraging biomechanical conditioning to build a forward model of growth.